\documentclass[11pt]{article}

\usepackage[preprint]{acl}

\usepackage{times}
\usepackage{latexsym}

\usepackage[T1]{fontenc}

\usepackage[utf8]{inputenc}

\usepackage{microtype}

\usepackage{inconsolata}

\usepackage{multirow}
\usepackage{multicol}
\usepackage{graphicx}
\usepackage{xspace}
\usepackage{booktabs}
\usepackage{amssymb}
\usepackage{enumitem}
\usepackage[table]{xcolor}
\usepackage{colortbl}
\usepackage{hyperref}
\usepackage{xurl}
\usepackage{amsmath}
\usepackage{tabularx}
\usepackage[autostyle,german=guillemets]{csquotes}
\usepackage[english]{babel}
\newcommand{\haiku}{\texttt{Claude-Haiku-4.5}\xspace}
\newcommand{\gpt}{\texttt{gpt-4o}\xspace}
\newcommand{\llama}{\texttt{Llama-4-Scout-17B-16E}\xspace}
\newcommand{\qwen}{\texttt{Qwen2.5-VL-7B-Instruct}\xspace}
\newcommand{\internvl}{\texttt{InternVL3-8B-hf}\xspace}

\definecolor{corrshade}{RGB}{234,240,246}
\definecolor{qwenbg}{RGB}{241,232,232}
\definecolor{internbg}{RGB}{238,235,241}
\definecolor{llamabg}{RGB}{234,240,246}
\definecolor{gptbg}{RGB}{235,241,235}
\definecolor{claudebg}{RGB}{242,239,235}

\title{How Context Shapes Linguistic Judgment by Humans and Models}

\author{
 \textbf{Hyewon Jang\textsuperscript{1}},
 \textbf{Nikolai Ilinykh\textsuperscript{1,2}},
 \textbf{Shalom Lappin\textsuperscript{3,4}},
 \textbf{Sharid Loáiciga\textsuperscript{1}},
 \textbf{Jey Han Lau\textsuperscript{5}} \\
 \textsuperscript{1}University of Gothenburg,
 \textsuperscript{2}Chalmers University of Technology \\
 \textsuperscript{3}Queen Mary University of London,
 \textsuperscript{4}King's College London,
 \textsuperscript{5}University of Melbourne \\
}

\begin{document}
\maketitle
\begin{abstract}

We examine the influence of context on sentence relatedness judgment by manipulating two conditions (\textit{modality} $\times$ \textit{relevance}). We find that context raises sentence relatedness judgment by humans overall. Textual contexts raise relatedness judgments more than visual contexts, supporting a multi-channel model of working memory, described in the literature. Relevant contexts raise relatedness judgments for all sorts of sentence pairs, while irrelevant contexts only raise them for related pairs, supporting a discourse coherence effect, as identified in prior work. We find that proprietary models behave quite similarly to humans when integrating previous contexts, while open-source models do not, with irrelevant textual contexts being the strongest confusion case for them. 

\end{abstract}

\section{Introduction}

Context plays a fundamental role in how humans interpret language. Previous work showed that context influences how humans and LLMs interpret sentence acceptability, which incorporates syntactic and semantic interpretation \cite{jang-etal-2026-predicting, lau-2017-cognitive}. \citet{lau-etal-2020-furiously} report that context raises the perceived acceptability of ill-formed sentences. Such results provide evidence to support a communication-based hypothesis i.e., acceptability corresponds to how well humans can reconstruct the intended meaning \cite{ryskin2026integrated, gibson-noisy-2013}, rather than a gradient-grammaticality hypothesis i.e., acceptability corresponds to the weighted sum of grammatical violations \cite{pullum2001}, because the latter would not explain the increased rating for ill-formed sentences with the introduction of a context.

Here, we are interested in exploring this further by introducing another related, but distinct task: sentence relatedness judgment. Semantic relatedness refers to how closely two sentences are connected in meaning, even when they express different situations \cite{ousidhoum-etal-2024-semrel2024, abdalla-etal-2023-makes}. The relatedness of two sentences depends not only on their semantic meanings, but also on the context. With this new task, we examine how context influences primarily semantic interpretation, with syntax set aside. 
We conduct experiments in which human participants judge the relatedness of a sentence pair following a context. We manipulate two aspects of the context: its relevance to the target sentence (relevant or irrelevant) and its modality (textual or visual). Table~\ref{tab:overview-experiment} illustrates the experimental setup. 

\begin{table}
    \centering
        \begin{tabular}{clp{5.5cm}}
            \toprule
            \multirow{5}{*}[-12pt]{\rotatebox[origin=c]{90}{Context}}
            & N  & $\varnothing$ \\
            & TR & Emma was going to school when she saw a lost kid. \\
            & TI & We were witnessing a technological advancement. \\
            & VR & \{Visual depictions of TR\} \\
            & VI & \{Visual depictions of TI\} \\
            \midrule
            \multirow{3}{*}[-6pt]{\rotatebox[origin=c]{90}{Sentence Pair}}
            & S & \textbf{She thought she would have to help the kid.} \\
            & P & Calling the police was not possible. \\
            & P\,$'$ & The flowers on the street looked very pretty. \\
            \midrule
            \multicolumn{3}{c}{Q: On a scale of 1--4, how related are S and P($'$)?} \\
            \bottomrule
        \end{tabular}%
    \caption{General structure of the experiment.
    N = No context.
    TR = Relevant text context.
    TI = Irrelevant text context.
    VR = Relevant visual context.
    VI = Irrelevant visual context.
    S = Target sentence.
    P = Related pair sentence from the same document.
    P\,$'$ = Unrelated pair sentence from another document.}
    \label{tab:overview-experiment}
\end{table}

We report three main findings in this work. First, contexts raise human judgment on the semantic relatedness of a sentence pair, with textual contexts yielding stronger influence than visual contexts, in line with a multi-channel model of working memory \cite{BADDELEY197447}, and experimental work on a different linguistic task \cite{jang-etal-2026-predicting, lau-etal-2020-furiously}. 
Second, the relevance of a context to a sentence influences relatedness judgments in distinct ways, supporting a discourse coherence account \cite{lau-etal-2020-furiously}. Third, these patterns are generally captured by proprietary large language models, but, to a much more limited degree, by open-source models. We discuss our results in connection with prior work to support our general account of the influence of context on linguistic judgment.

\section{Related work}
\label{sec:related-work}

\paragraph{Sentence relatedness and discourse processing}

Semantic relationships between linguistic units play an important role in discourse processing. They have been exploited in NLP tasks such as text and dialogue segmentation. \citet{hearst-1997-text} uses lexical cohesion to identify topic boundaries in text, and \citet{choi-2000-advances} uses relative rankings of sentence similarity to identify topic shifts. More recently, \citet{xing-carenini-2021-improving} use coherence scores between utterance pairs for dialogue topic segmentation. Despite its importance in those works, semantic relatedness has received less attention as an explicit sentence-level judgment task. Most prior work has focused on word similarity \citep{merlo-ackermann-2018-vectorial, de-deyne-etal-2016-predicting}, and sentence-level research has largely focused on semantic similarity. \citet{abdalla-etal-2023-makes} introduce sentence-level semantic relatedness as an independent task, and \citet{ousidhoum-etal-2024-semrel2024} extend it to a multilingual setting. Semantic relatedness includes different dimensions of meaning, including topic overlap, entailment, and temporal relations \citep{ousidhoum-etal-2024-semrel2024}. 

\paragraph{Effects of textual an visual context on linguistic judgment}

\citet{lau-etal-2020-furiously} report that preceding textual context influences sentence acceptability judgments through a compression effect, whereby ratings move to the middle of the rating scale, and a discourse effect, in which relevant contexts raise acceptability ratings of otherwise ill-formed sentences. \citet{jang-etal-2026-predicting} extend this work to visual contexts, but they find no comparable effect for context in that modality. Since sentence acceptability involves both syntactic and semantic-pragmatic factors \citep{lau-2017-cognitive}, we use sentence relatedness as a primarily semantic task to examine more directly the influence of context on semantic judgment. 

Contextual influence on similarity judgments has also been studied in cognitive psychology. \citet{king-1988-similar} reports that both similar and dissimilar contextual (lexical) stimuli can increase perceived similarity between word pairs. This suggests that context can influence similarity judgments beyond merely providing additional shared information. 
We extend this line of investigation to sentence-level relatedness judgments and examine whether similar effects arise with textual and visual contexts.

\paragraph{Cognitive accounts of contextual influence}

\citet{BADDELEY197447} propose a multicomponent model of working memory in which verbal and visual information are processed in separate subsystems. Subsequent work develops this distinction, and it examines how these subsystems interact with a central executive responsible for attentional control \citep{baddeley-2001-working}. Visual information can also directly influence language comprehension, as demonstrated by \citet{tanenhaus-1995-integration}. They report that visual context affects spoken-word recognition and syntactic processing from the earliest stages of comprehension. 

Cognitive load theory further proposes that working memory has limited processing capacity, and that excessive demands can diminish task performance \citep{sweller-1994-cognitive, paas-etal-2003-cognitive-load-measurement, klingberg-2009-overflowing}. This provides a possible explanation for why processing preceding context may influence subsequent linguistic judgments, in particular when additional information competes for cognitive resources.

\section{Data}
For our experiment, we collect 165 documents\footnote{As our study is a processing analysis, we select a relatively small sample, given the expense of obtaining it via crowdsourcing.} of various lengths (72 -- 3860 words) from Wikinews\footnote{\url{https://en.wikinews.org/wiki/Main_Page}} (non-fiction; N=90) and fiction books (N=75). We select documents that were created between 2025 and 2026, to minimize data contamination issues for the modeling experiments reported in Section~\ref{sec:modeling}. For each document, we keep sentences between the length of 7-45 words, and we randomly sample 7 consecutive sentences (S0 -- S6). For each document, S0 is used as a context, S1 as the target sentence, and a randomly selected sentence from S2 to S6 as a pair sentence. Our inspection indicates no evidence to suggest that S1-S2 pairs are more similar than, say, S1-S3 pairs. Instead of selecting only S1-S2 or S1-S3, we vary pair distances to allow  for a range of semantic relations among the sentence pairs. We source 80\% of the sentence pairs from the same document (S-P in Table~\ref{tab:overview-experiment}) and 20\% from different documents (S-P$'$ in Table~\ref{tab:overview-experiment}) to get a variation of sentence relatedness.
Following \citet{jang-etal-2026-predicting}, we create images describing S0 (visual context) by prompting GPT-5 with \textit{``Generate an image that describes or is relevant to this sentence"}. We make this design choice to be able to connect sentences with visual contexts. Relevant contexts are S0 sourced from the same document as S1, and irrelevant contexts are S0 sourced from a different document from S1. 
Table~\ref{tab:overview-experiment} shows the overall structure of the context and sentence pairs.

\section{Human experiment}
\label{sec:human-experiment}
\subsection{Setup}

We distribute 165 sentence pairs into 11 batches, such that each participant would rate the relatedness of 15 pairs. Each sentence pair is rated in 5 different conditions -- with no prior context (N), with preceding textual context (TR, TI), and with preceding visual context (VR, VI) -- and by 7 human raters in each condition.\footnote{In our pilot study, the mean standard deviations plateau after about 6-7 raters.} No participant rates the same pairs more than once. In contextual conditions (all except N), raters first solve tasks on contexts (\textit{Which word is not related to the sentence? / Which object is not in the image?}), to ensure that they pay attention to the context, before being prompted to judge the relatedness of the sentence pair. Data provided by 5\% of human raters are removed, because they provide incorrect answers to more than 4 out of 15 contexts tasks, or they fail additional attention check questions (\textit{Select this option for the attention check}). The raters are paid at the rate of 9 GBP/hour. They are, on average, 39 years old (+/- 11), and gender-balanced. See Figure~\ref{fig:ff} in Appendix~\ref{sec:appendix} for an example screen.

\subsection{Analysis and results}

\paragraph{Descriptive statistics} 
Table~\ref{tab:human-descriptive} shows descriptive statistics of the relatedness ratings of sentence pairs. As expected, pairs sourced from the same document are generally rated as more related than pairs sourced from different documents. There is also less variability in the ratings for sentence pairs sourced from different documents (lower standard deviations), which indicates that people tend to be more consistent rating obviously unrelated sentence pairs, and less consistent in their judgments when they are more related. 

\begin{table}[t]
    \centering
    \begin{tabular}{ll@{\;\;}cc}
        \toprule
        \textbf{C} & \textbf{Doc} & \textbf{Mean} & \textbf{SD} \\
        \midrule
        \rowcolor{gray!12} N  & diff & 1.39 & 0.77 \\
        N  & same & 2.64 & 1.10 \\
        \midrule
        \rowcolor{gray!12} TR & diff & 1.57 & 0.95 \\
        TR & same & 2.82 & 1.06 \\
        \midrule
        \rowcolor{gray!12} TI & diff & 1.41 & 0.80 \\
        TI & same & 2.84 & 1.06 \\
        \midrule
        \rowcolor{gray!12} VR & diff & 1.47 & 0.84 \\
        VR & same & 2.76 & 1.09 \\
        \midrule
        \rowcolor{gray!12} VI & diff & 1.43 & 0.84 \\
        VI & same & 2.71 & 1.10 \\
        \bottomrule
    \end{tabular}
\caption{Mean and standard deviation of human ratings by condition (C) and sentence pair source (Doc).}
\label{tab:human-descriptive}
\end{table}

\begin{figure}[ht]
    \centering
    \includegraphics[width=.9\linewidth]{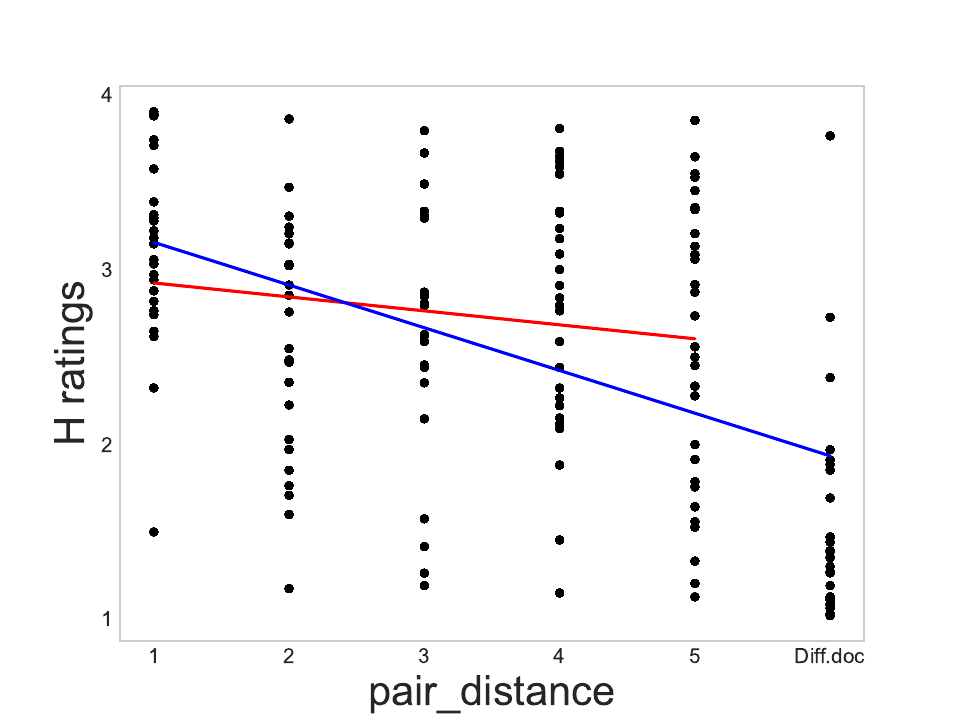}
    \caption{Human ratings of sentence pairs by the distance between the pairs. Regression line for all pairs (blue) and pairs from the same doc only (red).}
    \label{fig:pair-distance}
\end{figure}

\paragraph{Posthoc analysis/sanity check} We check the relationship between human relatedness ratings and pair distance (e.g., S1 -- S4: distance 3). Figure~\ref{fig:pair-distance} suggests that the relatedness ratings given by humans have a  tendency to decrease slightly as the distance between the pair grows (red line).

\begin{figure*}[t]
    \centering
    \includegraphics[width=.9\linewidth]{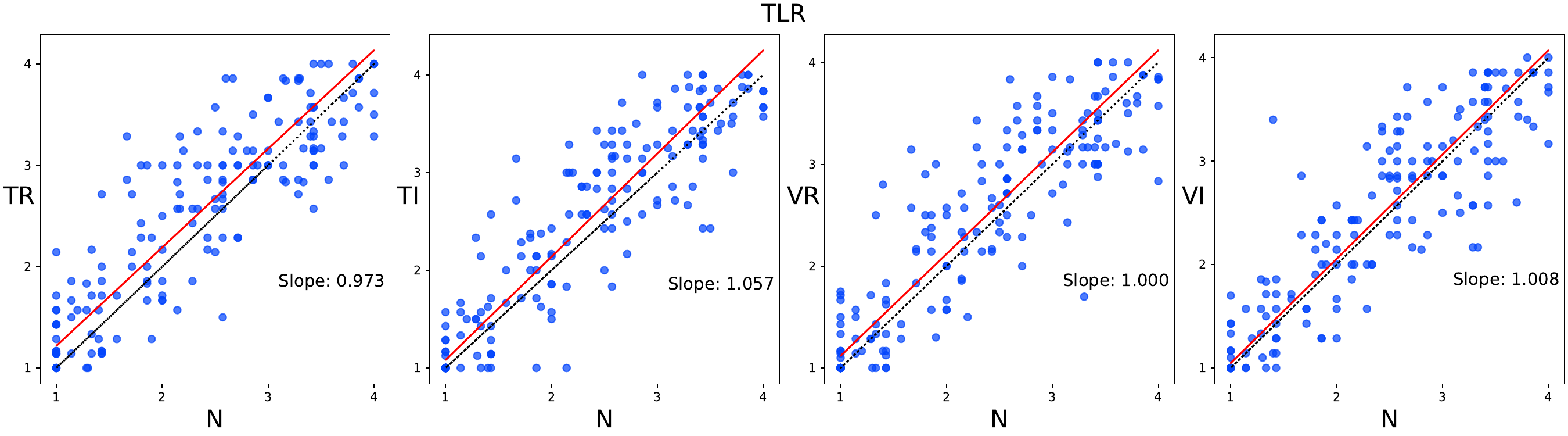}
    \caption{Total least square regression fit between relatedness ratings by humans (1-4) between two conditions.}
    \label{fig:tlr-humans}
\end{figure*}

\paragraph{Effect of context on relatedness ratings} Our main analysis looks at the differences in the mean relatedness ratings of the same sentence pair in different contextual conditions. This analysis does not require establishing a single context-independent ground truth rating for a given sentence pair, because our focus is the change (delta) in the relatedness ratings with the added context. To reduce the influence of variation across raters \citep{ousidhoum-etal-2024-semrel2024}, we also average the ratings for each pair in each condition provided by 7 participants.

Following \citet{lau-etal-2020-furiously}, we fit total least square regression lines between ratings in condition \textit{N} and each of the other conditions.
Figure~\ref{fig:tlr-humans} shows the regression lines (red) and the baseline that represents equal ratings in the two conditions (black).
The fitted lines suggest a general pattern of sentence pairs, where pairs with relatively high ratings in condition \textit{N} get higher ratings under textual context conditions (left two plots; top right corner).
Pairs with low relatedness ratings
in condition \textit{N} are rated as more related with relevant textual context (TR) prominently, and to a lesser extent with irrelevant textual context (TI) and relevant visual context (VR). Irrelevant visual context (VI) shows little effect on relatedness ratings. To better interpret these patterns, we conducted statistical tests. 

\paragraph{Do contexts raise relatedness ratings?} The first statistical test determines if the mean of ratings in the presence of textual or visual contexts are greater than the mean of the ratings without contexts (N-ratings).  For this analysis we aggregate relevant and irrelevant conditions to compute T-ratings (TR+TI) or V-ratings (VR+VI).
In Figure~\ref{fig:tlr-humans}, this corresponds to examining whether ratings with context lie, on average, above the baseline (black).
We conduct one-tailed paired t-tests for this\footnote{A two-tailed t-test would test whether T-ratings or V-ratings differ from N-ratings in either direction.}, and the results show that T-ratings are higher than N-ratings ($p<0.001$) and V-ratings are also higher than N-ratings ($p<0.01$).

\paragraph{Do T-contexts raise relatedness ratings more than V-contexts?} The second statistical test determines if the mean of ratings in the presence of textual contexts (T-ratings) are greater than those in the presence of visual contexts (V-ratings). As before, we aggregate relevant and irrelevant conditions to focus on T vs.\ V (TR+TI vs.\ VR+VI). In Figure~\ref{fig:tlr-humans}, it is the comparison of the two left plots versus the two right plots, in terms of which side has the TLR regression line (red) further away from the baseline (=ratings without context; black). We conduct one-tailed paired t-tests for this, testing it [T-ratings $-$ N-ratings] are larger than [V-ratings $-$ N-ratings]. 
The results show that [T-ratings $-$ N-ratings] are greater than [V-ratings $-$ N-ratings] ($p < 0.01$).

\paragraph{Do R-contexts raise ratings uniformly, while I-contexts raise ratings only for related pairs?} The third statistical test determines if relevant contexts (R-contexts) raise ratings uniformly across related and unrelated pairs, while irrelevant contexts (I-contexts) raise ratings more for related pairs than unrelated pairs. For this analysis we aggregate textual and visual conditions to only focus on R vs.\ I (TR+VR vs.\ TI+VI). In Figure~\ref{fig:tlr-humans}, it is the comparison between the first/third and second/fourth plots, to see  which side has a steeper red slope. We conduct a bootstrap test to compare [TLR slope (red) $-$ 1 (black) ] for the two sides. The results show that the I-slope is greater than the R-slope, which indicates that I-contexts raise relatedness ratings mostly for related pairs whereas R-contexts raise ratings for both related and unrelated pairs. But, when we check each modality separately (TR vs.\ TI \& VR vs.\ VI), only the TI-slope is steeper than the TR-slope ($p < 0.01$). The VI-slope is not steeper than the VR-slope ($p=0.4$). This indicates that the claim that I-contexts raise ratings only for related pairs holds true mainly for textual contexts.  

\subsection{Discussion}
Textual contexts raise the relatedness judgment more than visual contexts. This is in line with previous work on sentence acceptability judgment, where the presence of preceding textual contexts was found to compress human ratings on both ends \citep{lau-etal-2020-furiously}, but the presence of visual contexts did not have any effects \citep{jang-etal-2026-predicting}. The exact effect of contexts is different for each task (a raising effect vs.\ a compression effect), but the divergence in contextual modality follows the same pattern.
One possible explanation comes from the working memory account from cognitive theory \citep{BADDELEY197447}, which proposes partly separate subsystems for processing verbal and visuospatial information. Based on this theory, we can conjecture that preceding information in the same processing channel (text) influences the subsequent judgment to a higher degree than information in a different processing channel (image). 

Furthermore, we observe, from manual inspection, that textual contexts provide specific information (e.g., keywords) that might alter the judgment more substantively than visual contexts. This suggests that contexts of different modalities may convey varied amounts of information to individual humans, even if the visual input was based on the text \citep{larkin1987diagram}. It may take more processing steps to pull out concepts from an image and infer their connections to the sentence pairs.
See the example below (Ex.1), where T provides more specific information than V.

\begin{quote}
\noindent 
\textbf{Ex.1} \\
\textbf{Relevant context (V)}: \\
\includegraphics[width=0.9\linewidth]{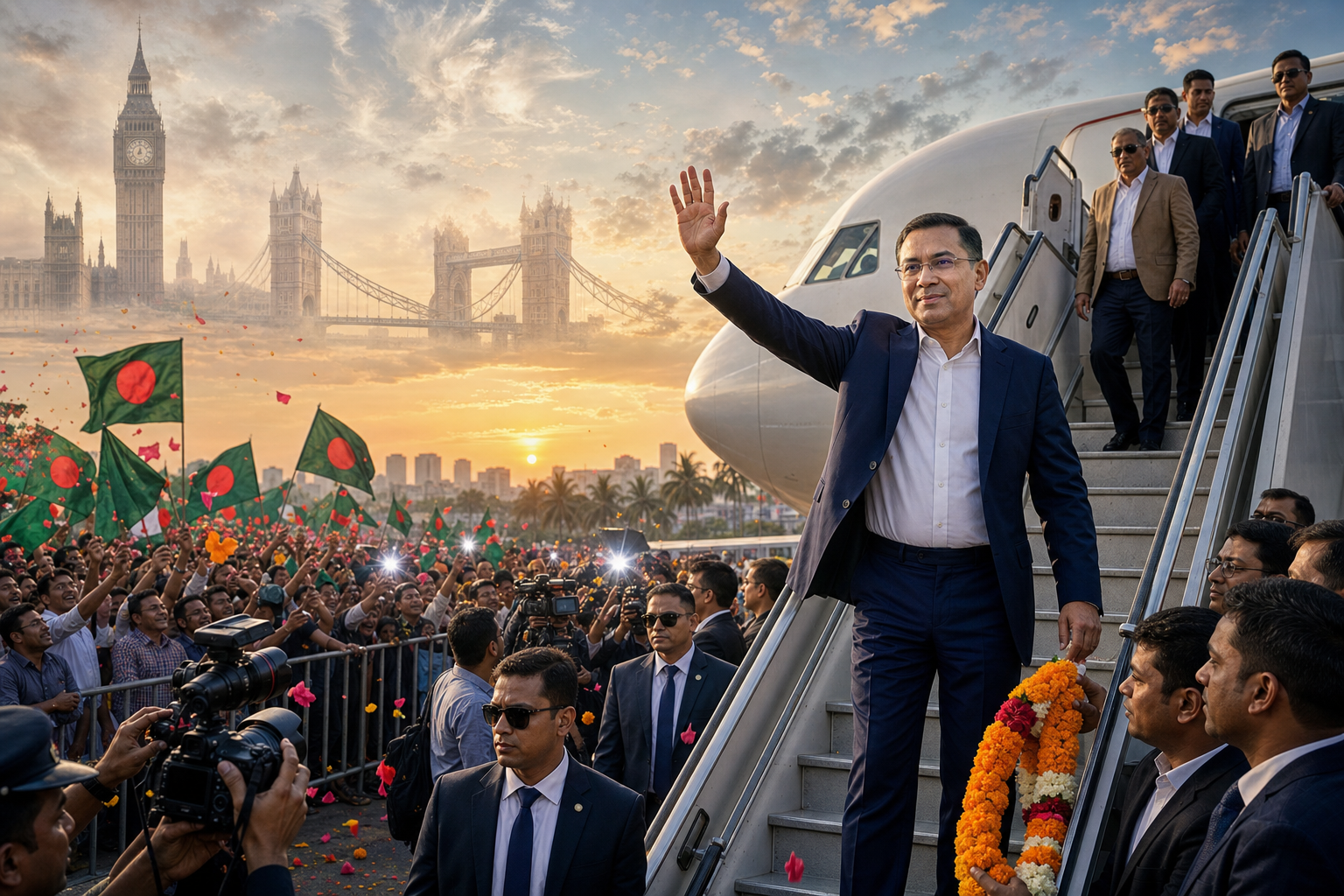} \\ 
\textbf{Relevant context (T)}: Tarique Rahman, the acting chairman of the Bangladesh Nationalist Party (BNP) returned to Bangladesh on December 25, 2025, landing in Dhaka after 17 years in self-imposed exile in London. \\
    \textbf{Sentence}:  His arrival marks a significant development in the country's political landscape following the ouster of former Prime Minister Sheikh Hasina in August 2024.  \\ 
    \textbf{Unrelated Pair}: He said that ``mistake" happened.
\end{quote}

\noindent 
But why do we get raised ratings at all, in the presence of a textual context (T), compared to the absence of it (N)? We speculate that humans are more confident in judging the similarity between a related sentence pair, when an additional related sentence provides a common ground (Figure~\ref{fig:tlr-humans} first figure, top right corner). In the example below (Ex.2), \textit{live performance} and \textit{malfunction} in the context add more confidence to the relatedness of the pair.

\begin{quote}
\textbf{Ex.2} \\ 
\textbf{Relevant context}: On Saturday, American pop music act Beyoncé halted a live performance at NRG Stadium in Houston, Texas due to a prop malfunction on the first night of a tour. \\ 
\textbf{Sentence}: In the middle of performing her song "16 Carriages", the Cadillac suspended in mid-air above the audience in which she was sitting began to tilt to one side. \\ 
\textbf{Related Pair}: She repeatedly said "stop" as the vehicle began to tilt.
\end{quote}

\noindent 
An irrelevant textual context (TI) also makes a related pair look more similar to each other by the effect of contrast (Figure~\ref{fig:tlr-humans} second figure, top right corner). To use an analogy, a black sheep makes the following two white(-ish) sheep look more similar to each other. 
These explanations are ultimately supported by the feature-based similarity account \cite{tversky1977features}, in which relevant context may highlight shared semantic content between sentences, while an irrelevant context may make that content more salient by contrast.

Interestingly, the raising effect is much lower when we have irrelevant contexts for unrelated pairs (Figure~\ref{fig:tlr-humans} second figure, bottom left corner), compared to relevant contexts for unrelated pairs (Figure~\ref{fig:tlr-humans} first figure, bottom left corner).
This could be explained by the discourse coherence effect mentioned in \citet{lau-etal-2020-furiously}, who argue that low human ratings (in their case, sentence acceptability ratings) increase only when presented with relevant contexts but not with irrelevant contexts.
Manual inspections of examples seem to support this, as we find that relevant contexts appear 
to provide keywords that trigger associations that had not been previously considered between the unrelated sentence pairs. For example, in Ex.1, one might make a connection between the \textit{Prime Minister} and \textit{he}, and associate \textit{mistake} with political scandals, concluding that the pair is related.

\paragraph{Comparison with sentence acceptability}

The contextual effect we see on sentence relatedness judgment (raising) is different from that on the linguistic task of sentence acceptability (compression) reported by \citet{lau-etal-2020-furiously}, or the absence of compression reported by \citet{jang-etal-2026-predicting} (see Section~\ref{sec:related-work} for a description of the compression effect). We attempt to compare the two tasks to reach a more general conclusion about the effect of contexts on linguistic judgment. While the sentence relatedness task turns on the perception of semantic properties, the sentence acceptability task combines recognition of syntactic and semantic features. This difference  goes some of the way to illuminating the divergence in rating patterns for the two tasks.

We inspect the distributions of the ratings to find that participants tend to select the maximum score of 4 in the sentence acceptability task, while not for sentence relatedness. To check if the difference in results (raising vs.\ compression) is a pure artifact of the underlying distributions of the data, we manipulate the distributions to simulate more uniform distributions across ratings in the no-context (N) condition.\footnote{We manipulate the distribution of average human ratings in the N condition with bin=0.2 by removing portions of highly skewed ratings in repeated tries. Though this is not a perfect way to achieve more or less similar distributions, we chose this relatively quick approach to meet our goal.} 
Appendix Figure~\ref{fig:tlr-comparison} presents the post-manipulation regression results. 
Encouragingly, we still see compression for acceptability ratings, and raising for sentence relatedness ratings. The observations are therefore not affected by the underlying distribution of ratings. We conclude that divergence in the nature of contextual influence is driven by the processing differences between the tasks.

\section{Modeling experiment}
\label{sec:modeling}

Next, we examine whether models reproduce the contextual effects we found in human sentence relatedness judgments. We also evaluate how closely model ratings correlate with human ratings within each condition.

\subsection{Setup} 
\label{sec:modeling-setup}

We used three open-source models and two proprietary models for our modeling experiments. To minimize data contamination, we choose models that were released before the creation of the sentence pairs, when possible: \internvl (2025-04), \qwen (2025-01), \llama (2024-08 knowledge cut-off), \haiku (2025-10), \gpt (2024-05). 
We prompt these models with the same conditions as in Section~\ref{sec:human-experiment} (\textit{N, TR, TI, VR, VI}), and in three settings: 
\vspace{0.3em}

\begin{enumerate}[nolistsep, leftmargin=*]
    \item \textbf{Single-turn prompting}: \textit{Given the context, how related are the sentence pair?} 
    \item \textbf{Two-turn prompting}: \textit{Which word is not related to the sentence? / Which object is not in the image?} $\rightarrow$ \{model answer\} $\rightarrow$ \textit{Rate the pairs}. This setup is identical to the human experiment in Section~\ref{sec:human-experiment}.
    \item \textbf{Calculations of pair probability}: \\ P(Pair|Context+Sentence) or P(Pair|Sentence).
\end{enumerate}
\vspace{0.3em}

\begin{figure*}[ht]
    \centering
    \includegraphics[width=.9\linewidth]{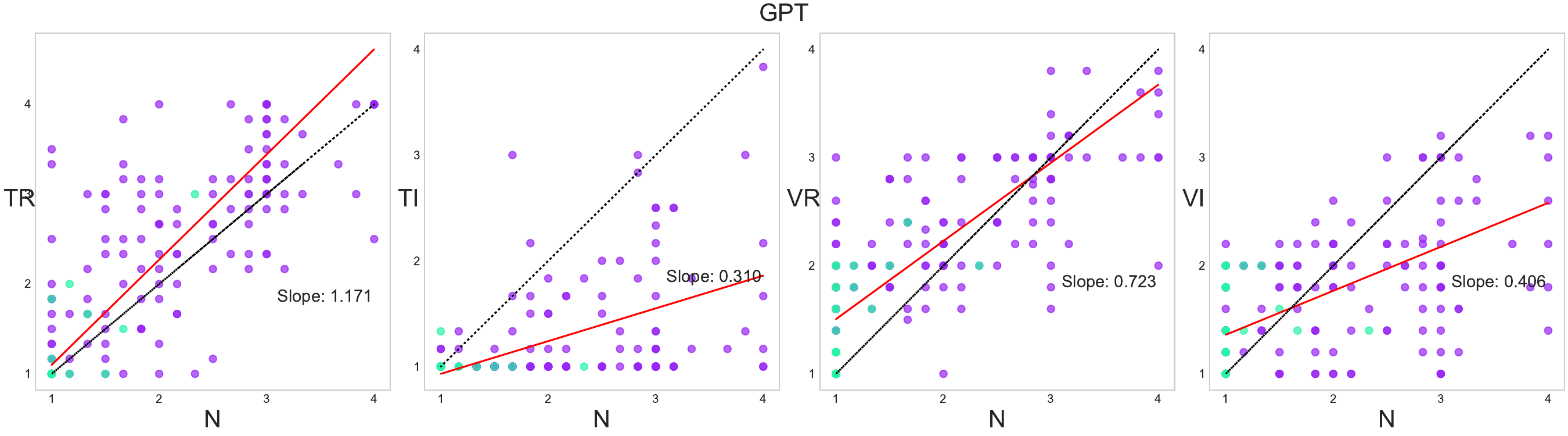}
    \includegraphics[width=.9\linewidth]{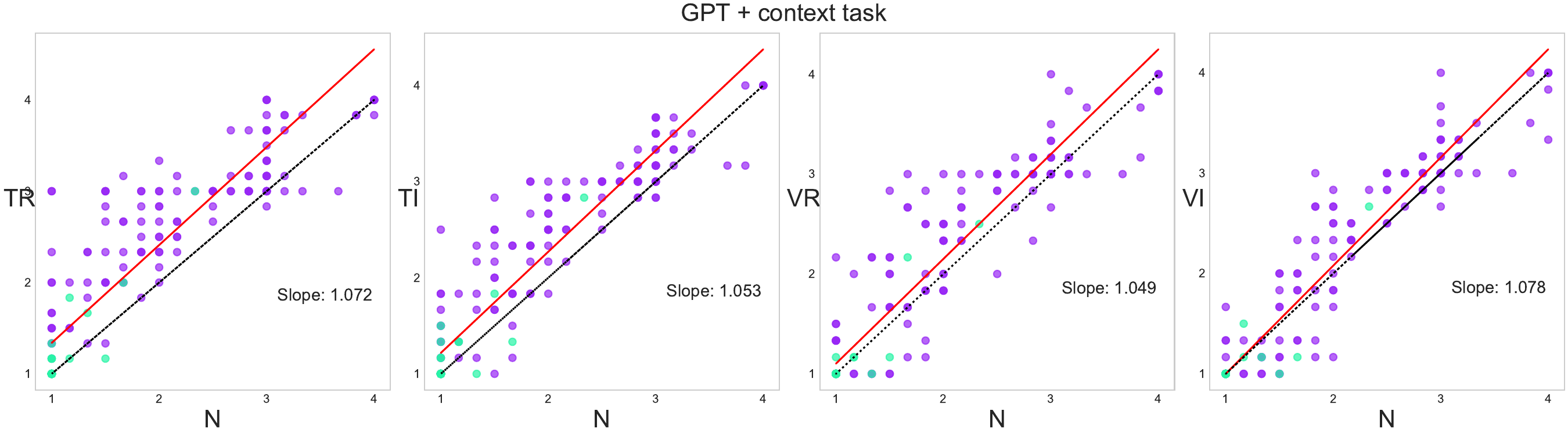}

    \caption{Total least square regression fit between GPT ratings in two conditions at a time, with single-turn prompting (top) and two-turn prompting (bottom). Green dots are pairs sourced from different documents. Other model results are shown in Appendix~\ref{sec:appendix} Figures~\ref{fig:tlr-models-rest}--\ref{fig:tlr-models-rest2}.}
    \label{fig:tlr-models}
\end{figure*}

\noindent We obtained predictions over 6 trials and conducted subsequent analyses using the average ratings from these trials. The decoding hyperparameters used are t=$1.0$ (temperature), top-p=$1.0$, top-k=$0$ for all models.\footnote{\haiku only accepts either temperature or p manipulation (not both), and so uses t=$1.0$ (temperature) and top-k=$0$.}

\subsection{Results}

\paragraph{Descriptive statistics} 
Table~\ref{tab:desc-model} shows aggregate average ratings by models. Sentence pairs that were sourced from the same document are rated as more related in general, but this tendency is substantially weakened in TI and VI in single-turn prompting (underlined and indicated in the $\Delta$). 

\begin{table}[ht]
\centering
\begin{tabularx}{\linewidth}{c@{\;\;}rc@{\;\;}c@{\;\;}cc@{\;\;}c@{\;\;}c}
\toprule
\textbf{\multirow{2}{*}{C}} & \textbf{\multirow{2}{*}{Doc}} & \multicolumn{3}{c}{\textbf{Single-Turn}} & \multicolumn{3}{c}{\textbf{Two-Turn}} \\ 
\cmidrule{3-8}
& & \textbf{M} & \textbf{SD} & $\Delta$ & \textbf{M} & \textbf{SD} & $\Delta$ \\
\midrule
\rowcolor{gray!12} N  & diff & 1.15 & 0.44 & -0.24 &  1.15 & 0.44 & -0.24 \\
N  & same & 2.09 & 0.96 & -0.55 & 2.09 & 0.96 & -0.55 \\
\midrule
\rowcolor{gray!12} TR & diff & 1.21 & 0.53 & -0.36 &  1.39 & 0.65 & -0.18 \\
TR & same & 2.31 & 1.00 & -0.51& 2.43 & 0.94 & -0.39 \\
\midrule
\rowcolor{gray!12} TI & diff & 1.06 & 0.29 & -0.35 & 1.22 & 0.51 & -0.19 \\
TI & same & \underline{1.29} & 0.60 & -1.55 & 1.81 & 0.91 & -1.03\\
\midrule
\rowcolor{gray!12} VR & diff & 1.38 & 0.80 & -0.09 & 1.08 & 0.30 & -0.39\\
VR & same & 2.08 & 1.01 & -0.68 & 2.10 & 1.02 & -0.66 \\
\midrule
\rowcolor{gray!12} VI & diff & 1.35 & 0.75 & -0.08 & 1.07 & 0.29 & -0.36 \\
VI & same & \underline{1.67} & 0.91 & -1.04 &  1.98 & 1.01 & -0.73\\
\bottomrule
\end{tabularx}
\caption{Mean (M), standard deviation (SD) of model ratings, and difference from human mean ($\Delta$), split by condition (C) and source documents of sentence pairs (Doc) in single-turn prompting and double-turn prompting.}
\label{tab:desc-model}
\end{table}

\paragraph{Comparison to human ratings across context conditions}

Figure~\ref{fig:tlr-models} shows the total least square regression results of model ratings (\textsc{gpt}; the rest in Appendix~\ref{sec:appendix} Figures~\ref{fig:tlr-models-rest}--\ref{fig:tlr-models-rest2}). Single-turn prompting appears to confuse both proprietary and open-source models in context conditions, possibly because models are forced to consider the context. even when it is irrelevant to the sentence pair. The conditions most affected by this confusion are irrelevant context conditions (TI \& VI), shown in the flat slope in the figure and lower average ratings for pairs from the same document in Table~\ref{tab:desc-model}.

Two-turn prompting produces a pattern much closer to human results for proprietary models (GPT and Claude), which are general raising when context is present, and larger raising with T contexts than V contexts. Given that the two-turn prompting is the same setting for human participants, this is not a surprise. However, this pattern is not found in smaller open-source models. From the plots, we do not observe much difference between single-turn and two-turn prompting results for open-source models (Appendix~\ref{sec:appendix} Figure~\ref{fig:tlr-models-rest}--\ref{fig:tlr-models-rest2}). One reason that the frontier models do considerably better than the open source models may be due to scale in model parameters and training data.

These results are reconfirmed in the Spearman correlations between human ratings and model ratings in Table~\ref{tab:corr}. GPT and Claude show high correlation scores in two-turn prompting (0.77 \& 0.69 for All), and their scores are consistent across different contextual conditions, indicating that they react to contexts in ways similar to humans. The irrelevant context conditions (TI \& VI) especially show a big jump between single-turn and two-turn prompting. 

Open-source models generally perform well in N. Two-turn prompting increases their correlation scores in V conditions, especially VI, but lowers them in TR condition. For TI, their ratings are extremely poorly correlated with human ratings, both in single-turn and two-turn prompting.

Some models, such as \textsc{qwen} and \textsc{claude}, exhibit grid-like ratings, which come from small variations in rating over several trials. This behavior persists even after temperature manipulation.

\begin{table}[t]
    \centering
    \begin{tabular}{l@{\;\;}c@{\;\;}c@{\;\;}c@{\;\;}c@{\;\;}c@{\;\;}c}
        \toprule
        \textbf{Model} & \textbf{All} & \textbf{N} & \textbf{TR} & \textbf{TI} & \textbf{VR} & \textbf{VI} \\
        \midrule
        & \multicolumn{6}{c}{Single-turn} \\ 
        \cmidrule{2-7}
        \cellcolor{qwenbg}\textsc{qwen}
        & 0.42 & 0.66 & 0.62 & $-0.01^{\dagger}$ & 0.58 & 0.41 \\
        \cellcolor{internbg}\textsc{intern}
        & 0.46 & 0.70 & 0.70 & 0.22 & 0.67 & 0.28 \\
        \cellcolor{llamabg}\textsc{llama}
        & 0.39 & 0.74 & 0.72 & 0.21 & 0.37 & $0.15^{\dagger}$ \\
        \cellcolor{gptbg}\textsc{gpt}
        & 0.49 & 0.77 & 0.71 & 0.37 & 0.65 & 0.21 \\
        \cellcolor{claudebg}\textsc{claude}
        & 0.48 & 0.63 & 0.63 & 0.18 & 0.65 & 0.37 \\
        \midrule
        & \multicolumn{6}{c}{Two-turn} \\ 
        \cmidrule{2-7}
        \cellcolor{qwenbg}\textsc{qwen}
        & 0.46 & 0.66 & 0.48 & $0.07^{\dagger}$ & 0.61 & 0.58 \\
        \cellcolor{internbg}\textsc{intern}
        & 0.56 & 0.70 & 0.60 & $0.11^{\dagger}$ & 0.75 & 0.69 \\
        \cellcolor{llamabg}\textsc{llama}
        & 0.53 & 0.74 & 0.55 & $0.11^{\dagger}$ & 0.72 & 0.68 \\
        \cellcolor{gptbg}\textsc{gpt}
        & 0.77 & 0.77 & 0.76 & 0.79 & 0.78 & 0.76 \\
        \cellcolor{claudebg}\textsc{claude}
        & 0.69 & 0.63 & 0.73 & 0.69 & 0.71 & 0.68 \\
        \bottomrule
    \end{tabular}
    \caption{Spearman correlations from single-turn prompting (top)
    and two-turn prompting (bottom).
    All correlations are significant ($p<0.05$) unless
    marked with $\dagger$.}
    \label{tab:corr}
\end{table}

\begin{table}[t]
    \centering
    \begin{tabular}{l@{\;\;}l@{\;\;}c@{\;\;}c@{\;\;}c@{\;\;}c@{\;\;}c}
        \toprule
        \textbf{Model} & \textbf{Measure} & \textbf{N} & \textbf{TR} & \textbf{TI} & \textbf{VR} & \textbf{VI} \\
        \midrule
        \cellcolor{qwenbg}
        & LP    & 0.33 & 0.42 & 0.24 & 0.35 & 0.32 \\
        \cellcolor{qwenbg}\multirow{-2}{*}{\textsc{qwen}}
        & PenLP & 0.33 & 0.39 & 0.24 & 0.39 & 0.33 \\
        \midrule
        \cellcolor{internbg}
        & LP    & 0.32 & 0.41 & 0.23 & 0.34 & 0.31 \\
        \cellcolor{internbg}\multirow{-2}{*}{\textsc{intern}}
        & PenLP & 0.32 & 0.39 & 0.23 & 0.35 & 0.31 \\
        \midrule
        \cellcolor{llamabg}
        & LP    & 0.31 & 0.44 & 0.21 & 0.34 & 0.34 \\
        \cellcolor{llamabg}\multirow{-2}{*}{\textsc{llama}}
        & PenLP & 0.32 & 0.41 & 0.22 & 0.34 & 0.32 \\
        \bottomrule
    \end{tabular}
    \caption{Spearman correlations between probability measures 
    and human ratings across conditions.}
    \label{tab:logits}
\end{table}

\paragraph{Probability-based measures} We follow \citet{lau-etal-2020-furiously} in calculating two versions of sequence probabilities for each sentence pair (normalized mean log probabilities and PenLP), either with or without a preceding context. This method was shown to be an effective proxy for models' sentence acceptability judgment, which is a task related to both syntax and semantics \citep{lau-2017-cognitive}. Table~\ref{tab:logits} shows the correlations between the probability measures and human ratings for sentence relatedness. The correlations hover around low to medium levels, in contrast to sentence acceptability, for which 0.75-0.76 in correlations are reported for two overlapping models (\textsc{qwen} \& \textsc{internvl}) in the N condition \citep{jang-etal-2026-predicting}. This may indicate that probability measures capture both syntax and semantics. By contrast, for rating semantic relatedness, primarily a semantic task, we observe lower scores due to the missing factor (syntax). One consistent pattern we observe is that the correlations in the TR condition are higher than other conditions for all models. A plausible explanation for this result is that a relevant textual context adds more cohesion to the relatedness of a sentence pair by providing more similar keywords. This raises the probability of S1 being followed by S2, compared to the likelihood of S1 and S2 alone. This pattern was not reported for sentence acceptability \cite{lau-etal-2020-furiously}.

\subsection{Discussion}
There is a wide performance gap between frontier and open-source models, and this finding is largely consistent with literature reporting high correlation between grammatical well-formedness judgment between frontier models with humans \cite{qiu-etal-2024-evaluating, ide-etal-2025-make}. 
Frontier models seem capable of processing context in a way similar to humans (being affected less by V-contexts). Considering that these models have completely different architecture, training regime, and applications from humans, it is peculiar that they exhibit what looks like an analogical processing pattern to humans on the semantic relatedness task. 
Irrelevant contexts confuse models in single-turn prompting, including the proprietary frontier models. This is not surprising, given that models are prompted to condition their prediction on prior context. However, proprietary models recover from this in the two-turn prompt setting, in contrast to open-source models. 

More broadly, our findings are relevant to many NLP tasks that rely  on context-free semantic benchmarks. Different results for these tasks might well be obtained if context is incorporated into these metrics.

\section{Conclusion}

Preceding context generally raises sentence relatedness ratings. Textual contexts have a stronger influence than visual contexts. This supports a multi-channel model of working memory \cite{BADDELEY197447}. It also accords with earlier work on the influence of textual and visual contexts on the task of sentence acceptability judgment \cite{jang-etal-2026-predicting}. The way in which context influences judgment is distinct between the two tasks. Relevant contexts raise ratings for both related and unrelated pairs, while irrelevant contexts mainly raise ratings for already related pairs, supporting a discourse coherence account suggested by \citet{lau-etal-2020-furiously}. These patterns are captured by large proprietary language models, which converge more closely on human performance for the sentence relatedness task, across all context types and modalities. Smaller open-source models reflect these patterns to a much more limited degree.

\section*{Limitations}
The two modalities of context are not exactly matched in their level of information, which may restrict the scope of our analysis. Future work will study the  integration of visual and textual information for both humans and models. The work reported here work is concerned with English data only. It is necessary to explore other languages to show that our findings are inter-linguistically robust. Finally, we intend to consider additional types of linguistic task to determine the extent to which our account of contextual influence on judgment generalizes across linguistic phenomena. 

\section*{Ethical considerations}

We took sentences available online for our experiments, for research purposes and fair use. We used AI tools to proofread code for modeling experiments, to implement statistical tests, and to identify relevant scienitific literature in the initial stage of our research. We did not use generative AI to draft or proofread the text of the paper. 


\bibliography{custom}

\newpage
\appendix

\section{Appendix}
\label{sec:appendix}

\begin{figure*}
    \centering
    \begin{minipage}[c]{.7\linewidth}
        \centering \text{Visual context (relevant)}
    \includegraphics[width=\linewidth]{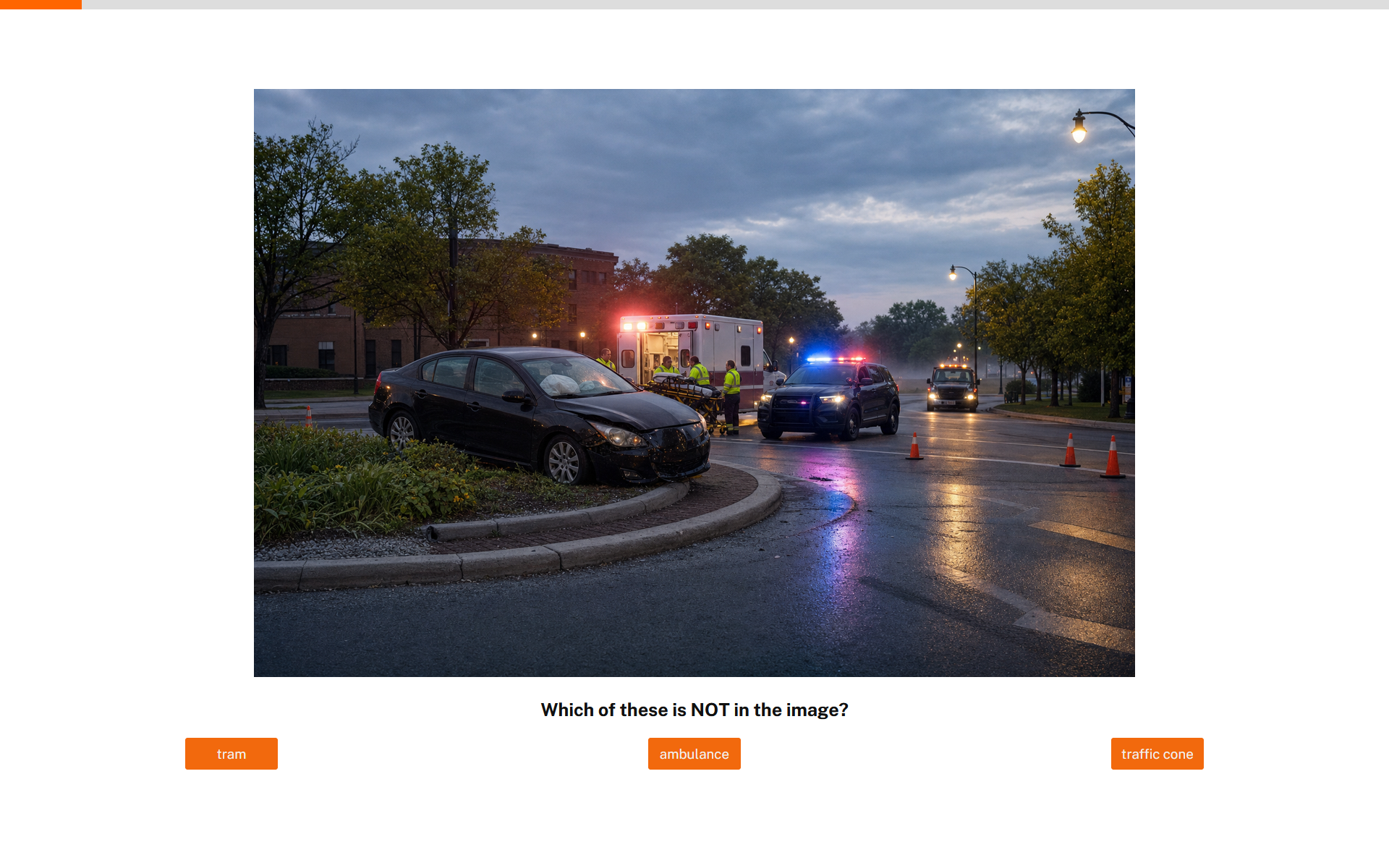}
    \end{minipage}
    \begin{minipage}[c]{.7\linewidth}
        \centering \text{Textual context (relevant)}
    \includegraphics[width=\linewidth]{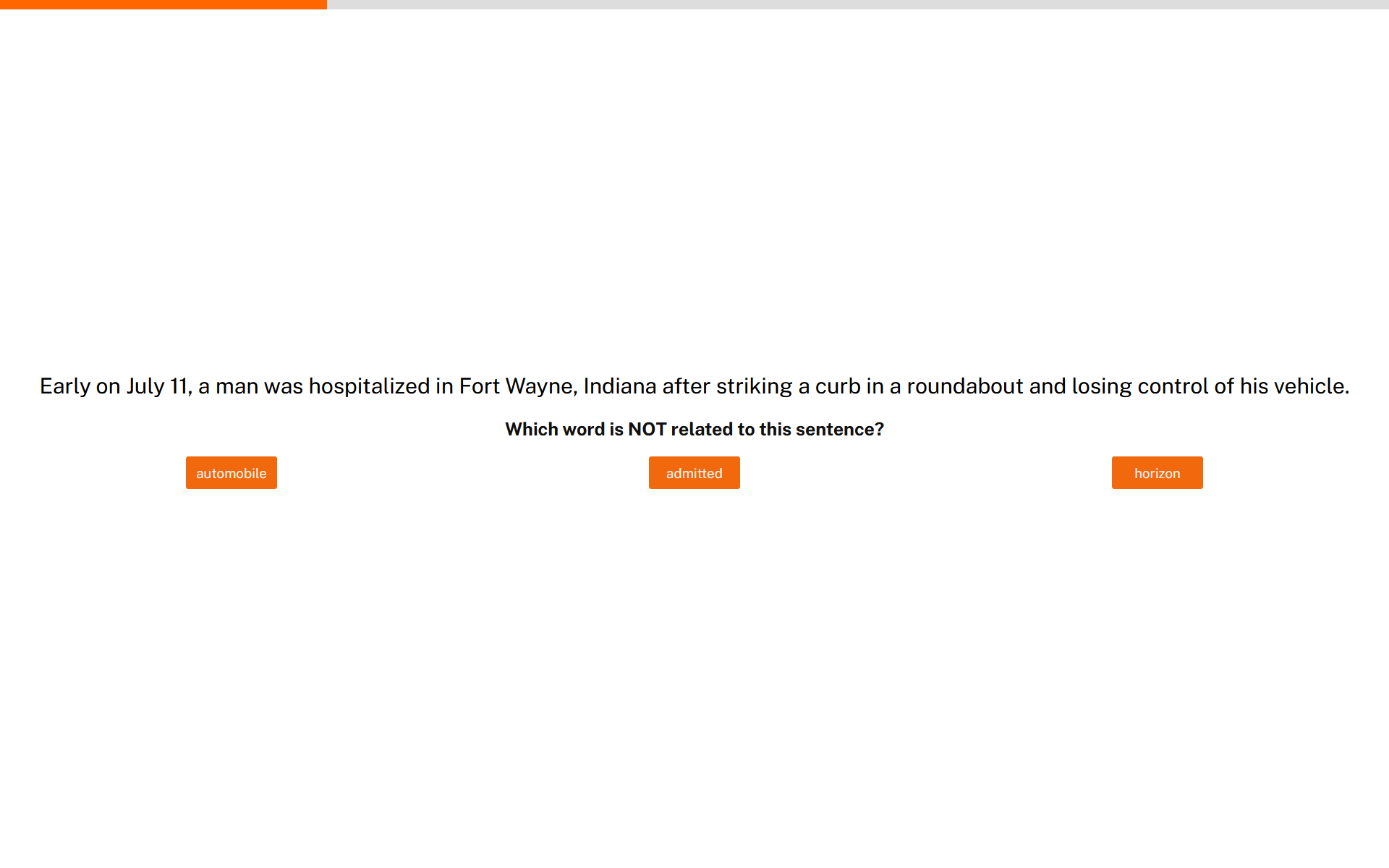}
    \end{minipage}
    \begin{minipage}[c]{.7\linewidth}
    \centering \text{Pair rating}
    \includegraphics[width=\linewidth]{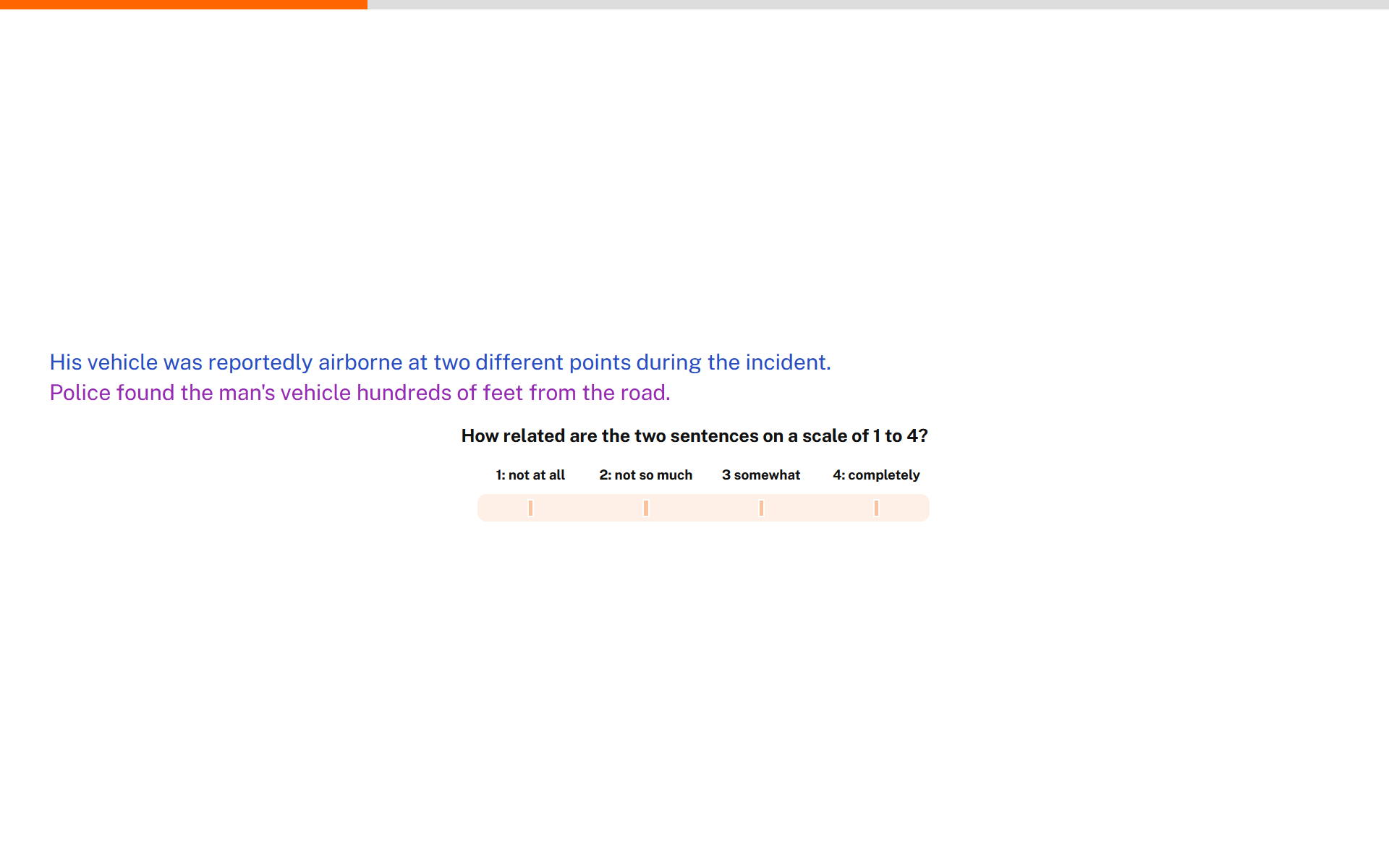}
    \end{minipage}
    \caption{Participant screen example.}
    \label{fig:ff}
\end{figure*}

\begin{figure*}[!ht]
    \centering
    \includegraphics[width=\linewidth]{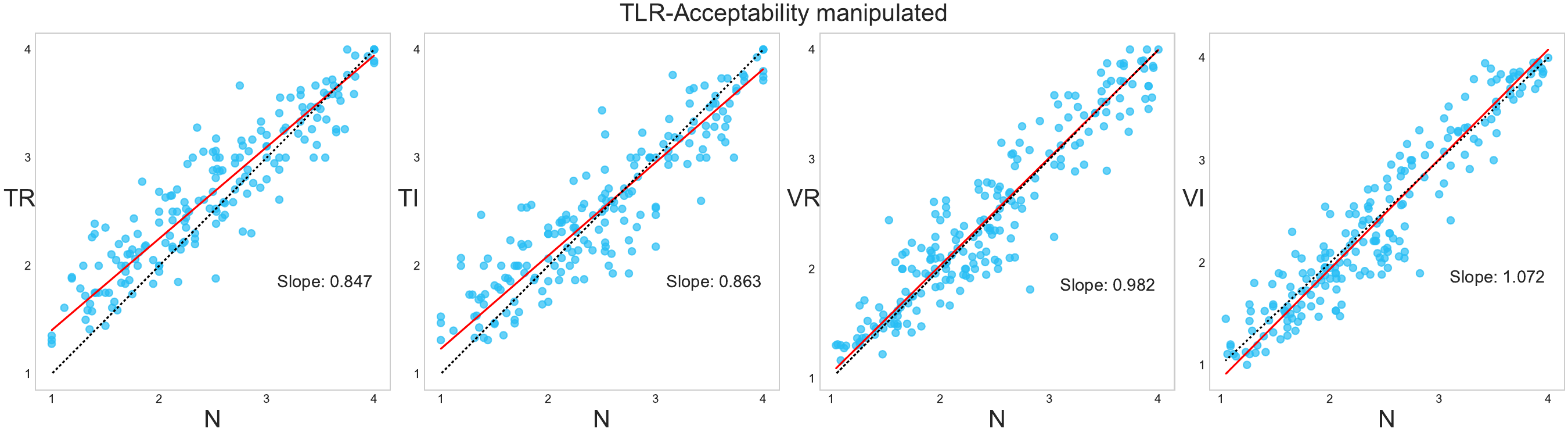}
   \includegraphics[width=\linewidth]{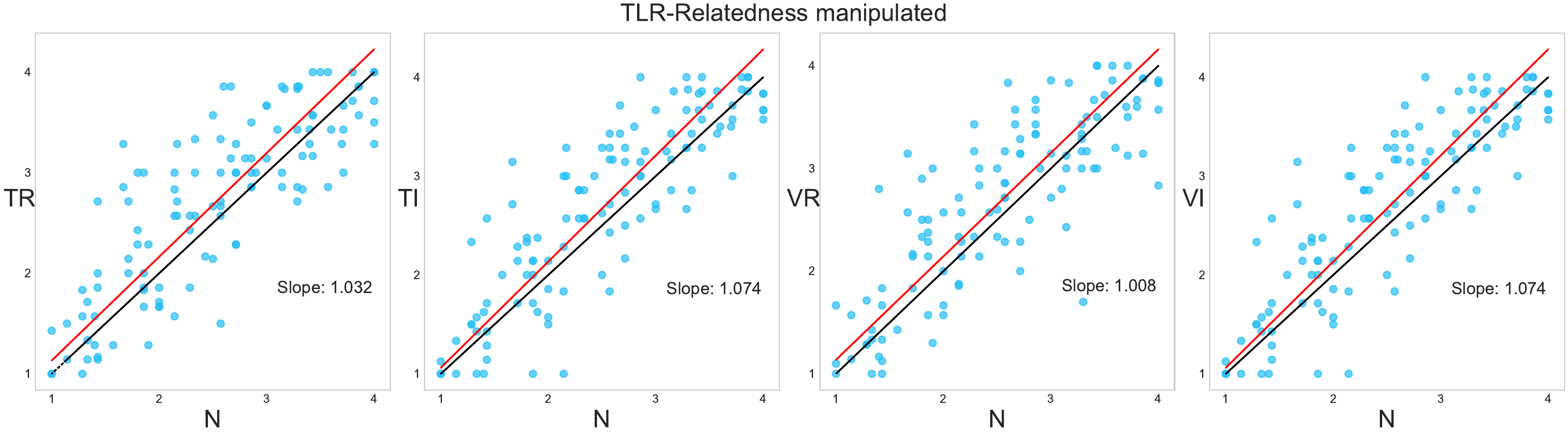}
    \caption{Total least square regression of human ratings in acceptability (top) and relatedness (bottom) after distribution manipulation. Acceptability distribution taken from \citet{lau-etal-2020-furiously} (left) and \citet{jang-etal-2026-predicting} (right), respectively.}
    \label{fig:tlr-comparison}
\end{figure*}

\begin{figure*}[ht]
    \centering
    
    \includegraphics[width=.9\linewidth]{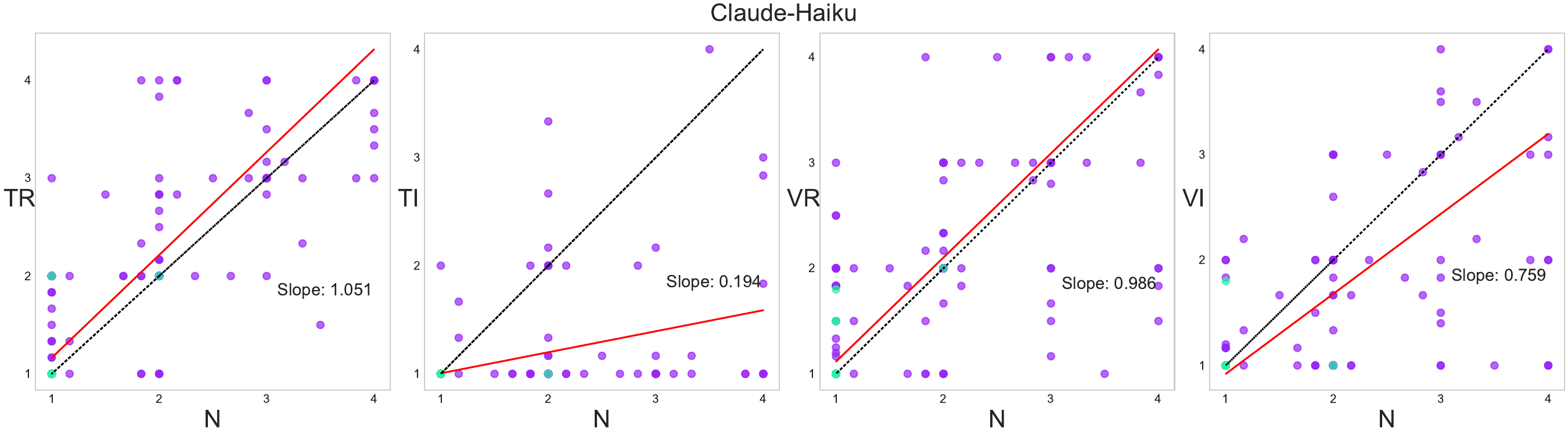}
    \includegraphics[width=.9\linewidth]{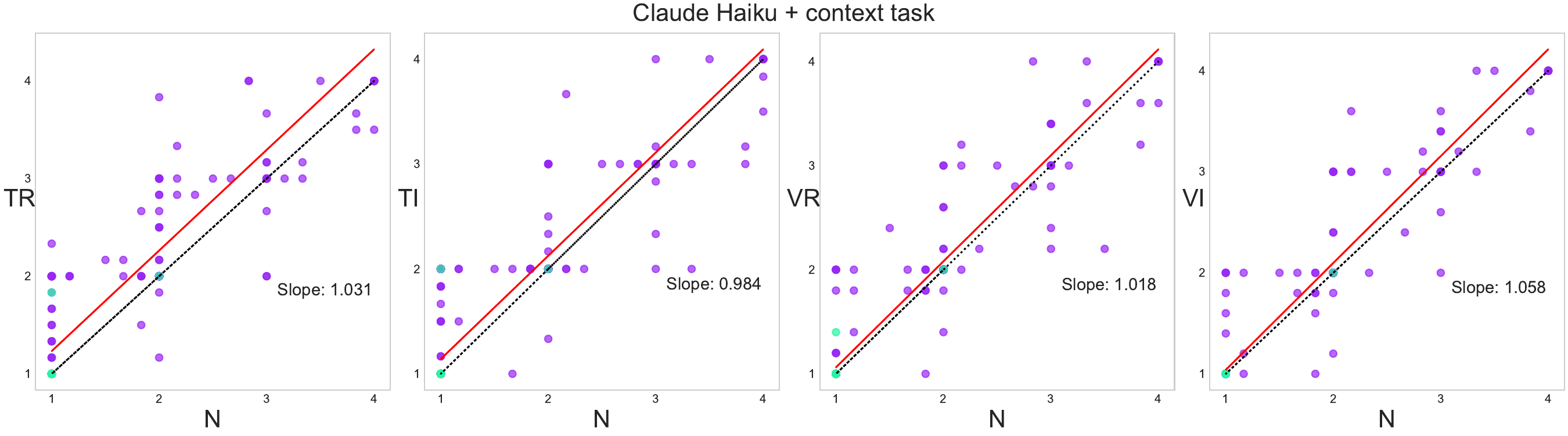}
    
    \caption{Total least square regression fit between \textbf{Claude} ratings in two conditions at a time, with single-turn prompting (top) and two-turn prompting (bottom). Green dots are pairs sourced from different documents.}
    \label{fig:tlr-models-rest}
\end{figure*}

\begin{figure*}[ht]
    \centering

    \includegraphics[width=.85\linewidth]{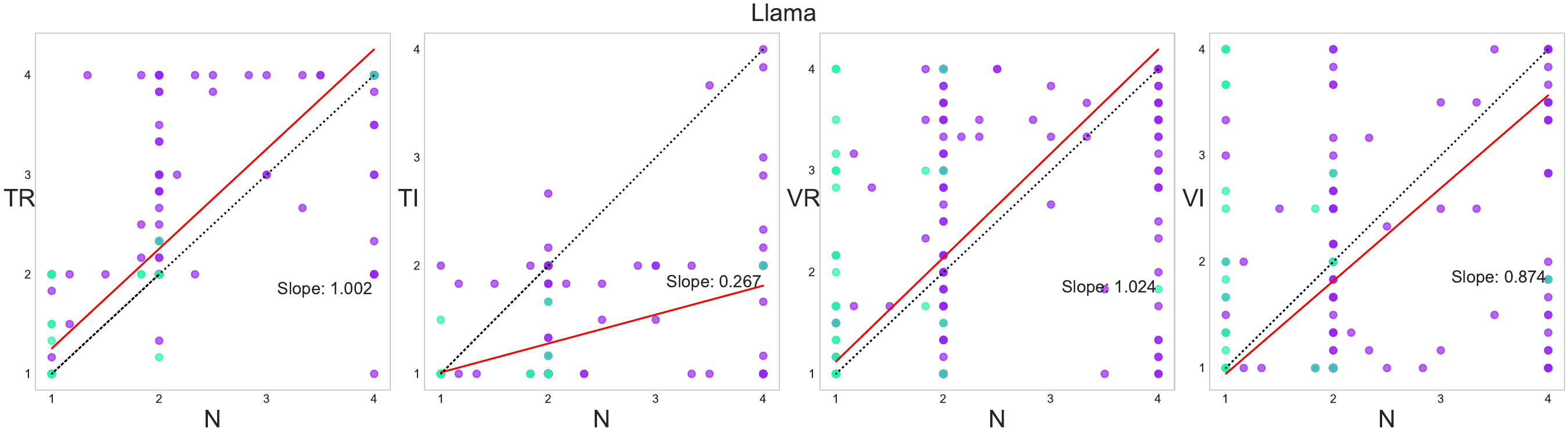}
    \includegraphics[width=.85\linewidth]{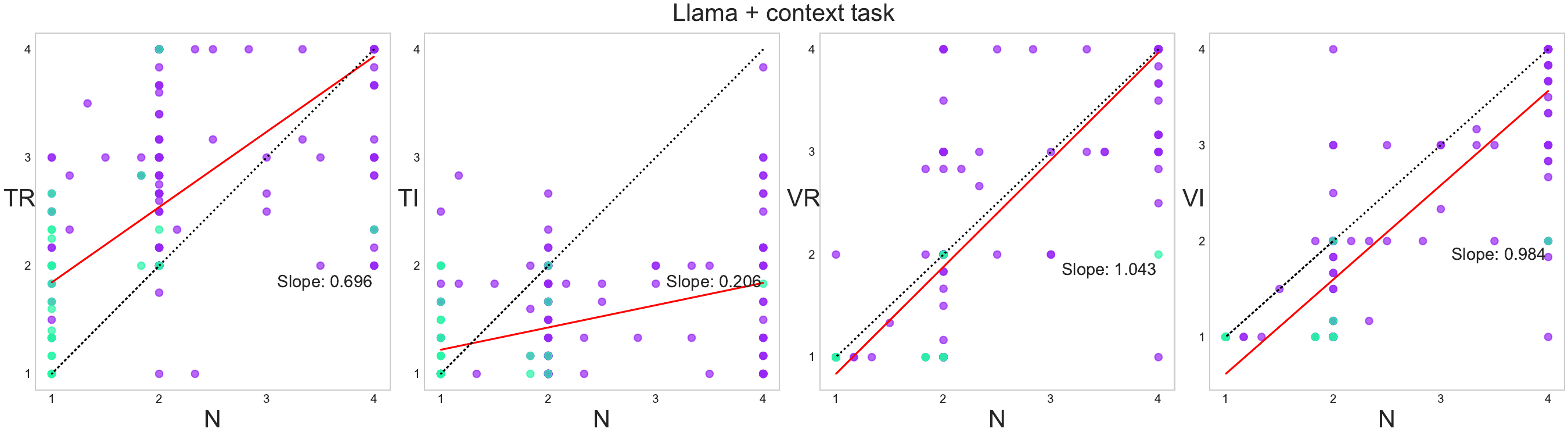}
    \includegraphics[width=.85\linewidth]{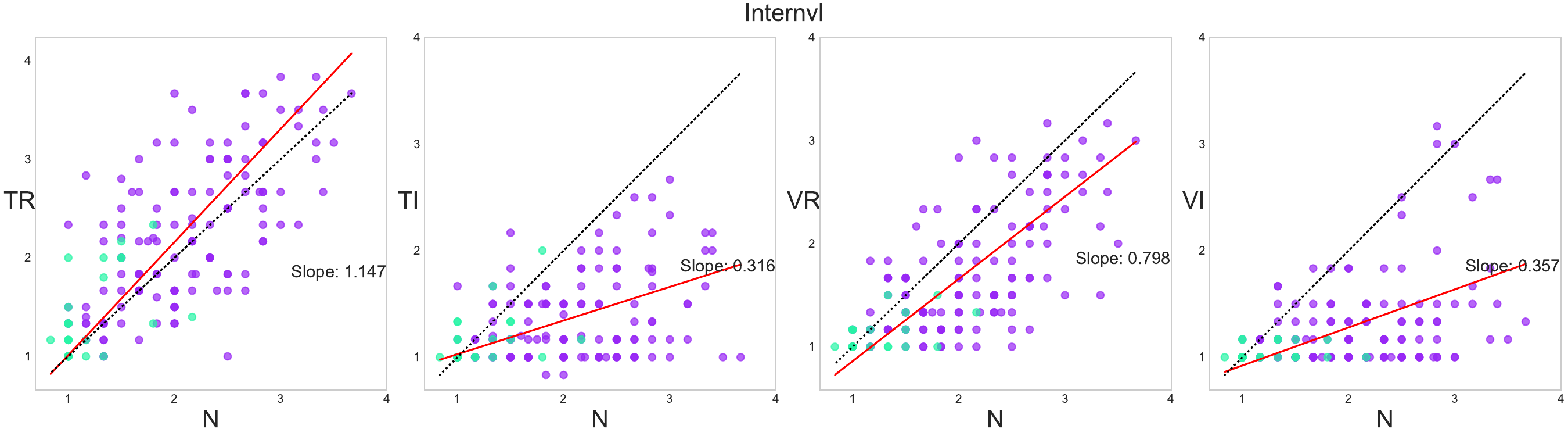}
    \includegraphics[width=.85\linewidth]{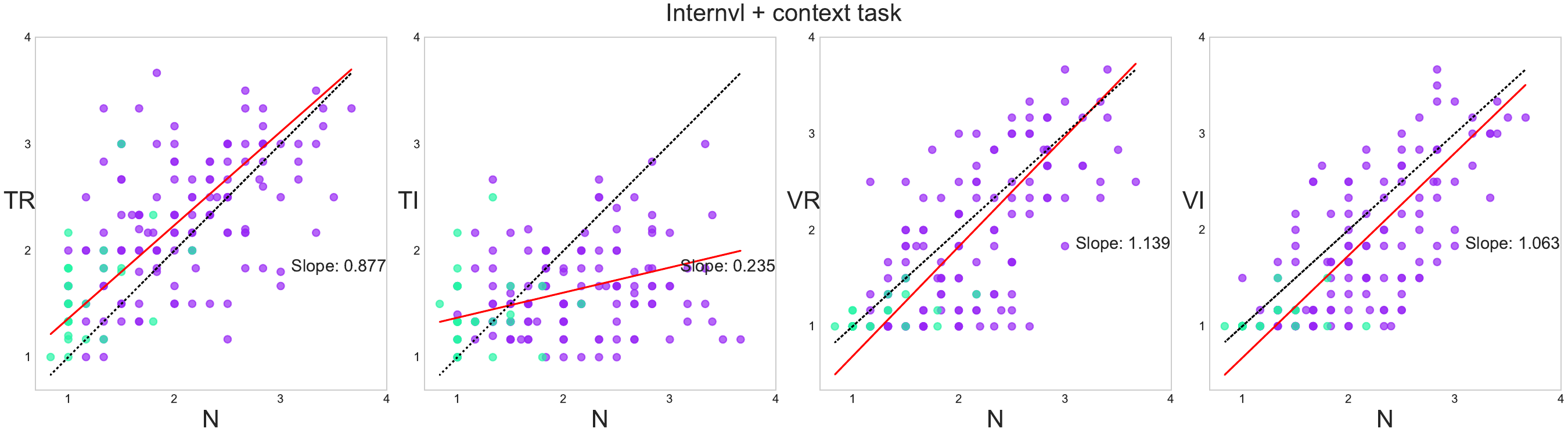}

    \includegraphics[width=.85\linewidth]{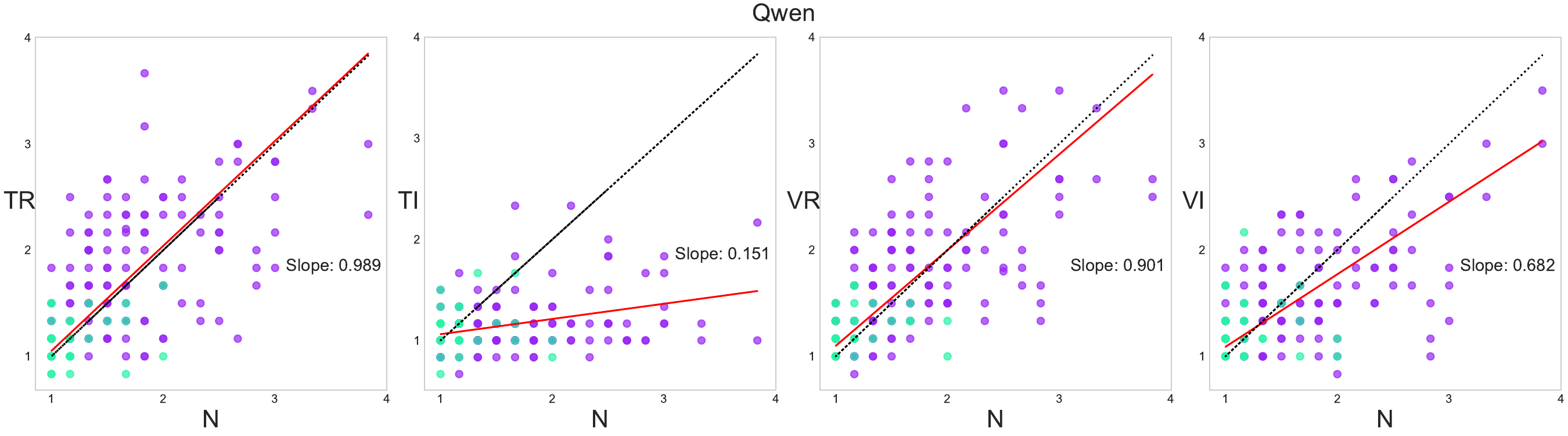}
    \includegraphics[width=.85\linewidth]{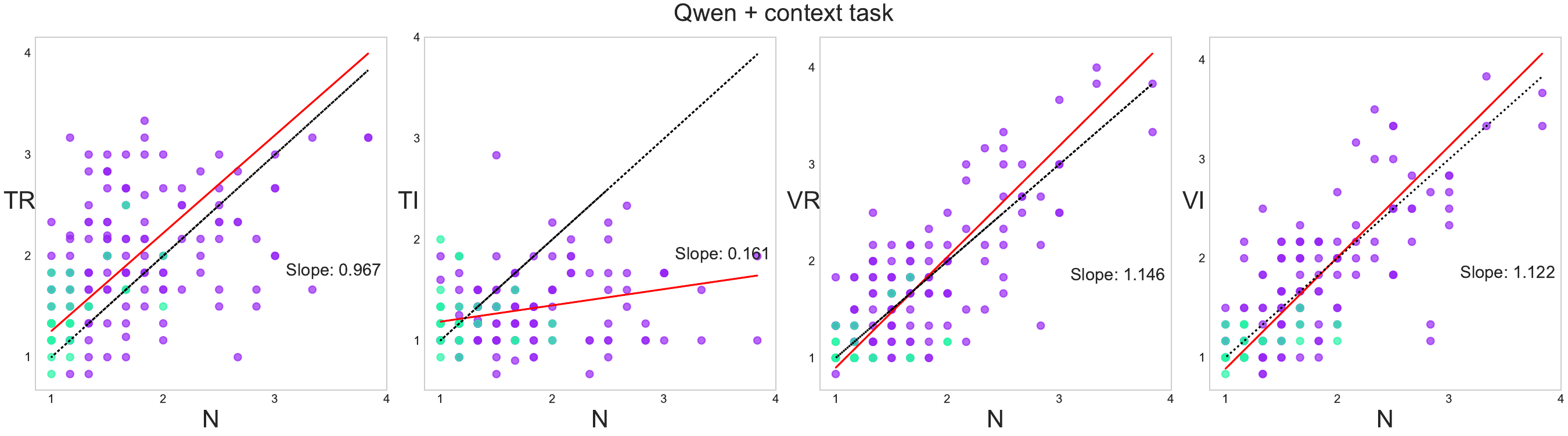}
        
    \caption{Total least square regression fit between \textbf{open-source} model ratings in two conditions at a time, with single-turn prompting (top) and two-turn prompting (bottom). Green dots are pairs sourced from different documents.}
    \label{fig:tlr-models-rest2}
\end{figure*}

\begin{figure*}
    \centering

    \includegraphics[width=\linewidth]{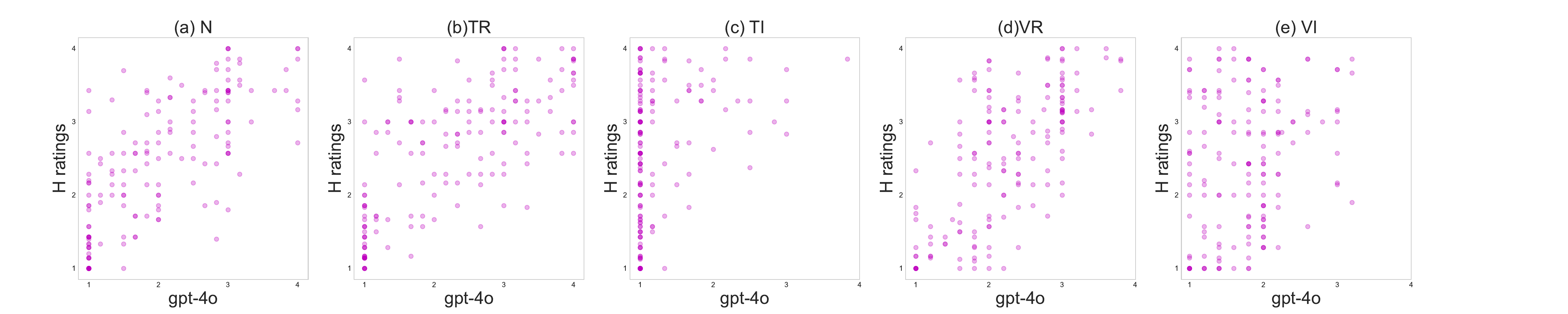}
    \includegraphics[width=\linewidth]{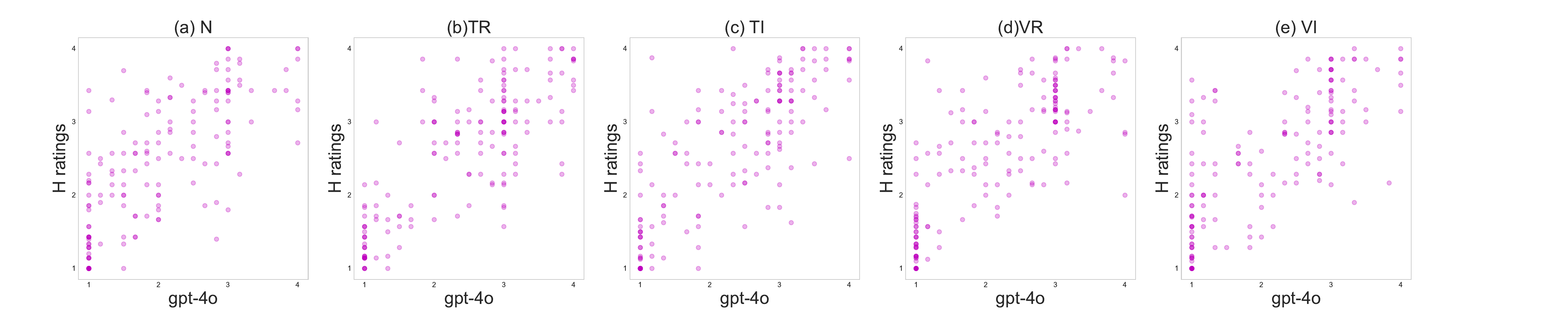}
    
    \includegraphics[width=\linewidth]{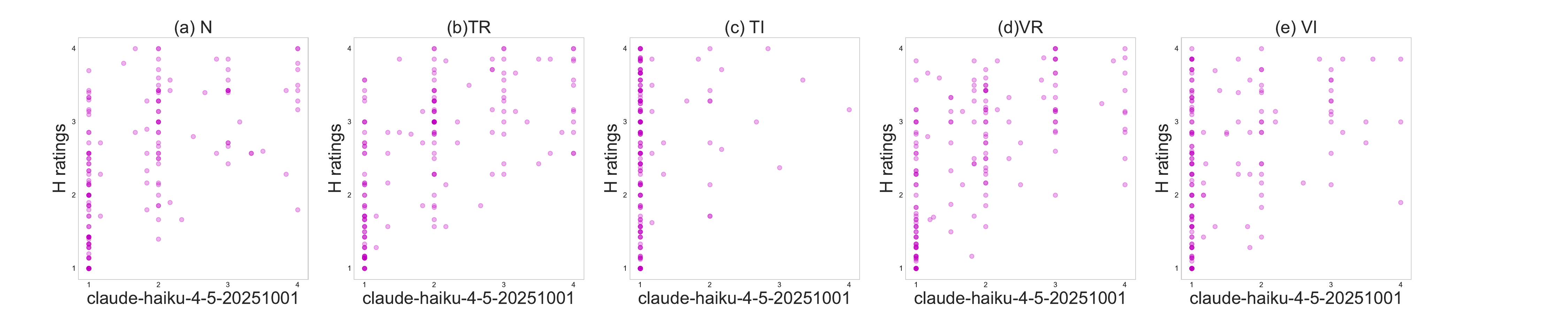}
    \includegraphics[width=\linewidth]{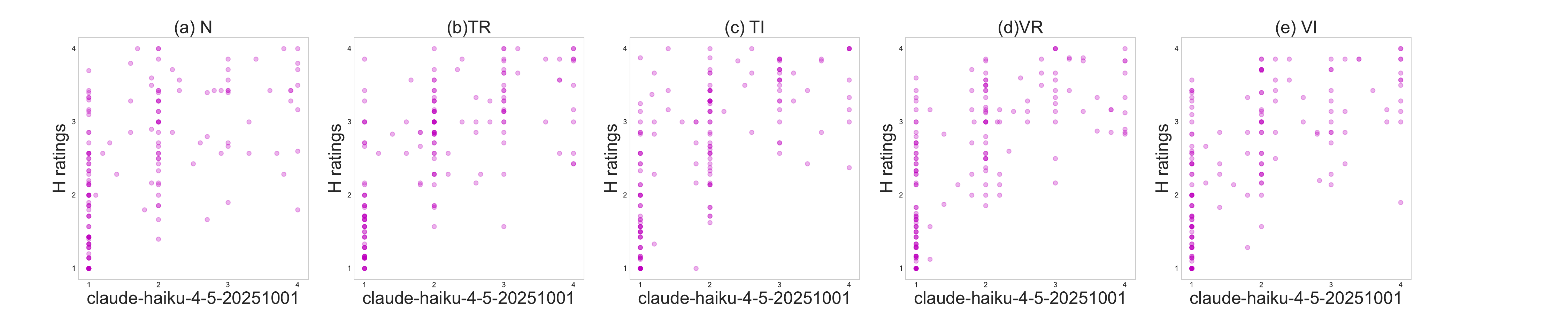}

    \caption{Ratings by humans (Y) and \textbf{proprietary} models (X). Single-turn prompting followed by two-turn prompting for each model.}
    \label{fig:human-model-proprietary}
\end{figure*}

\begin{figure*}
    \centering

    \includegraphics[width=\linewidth]{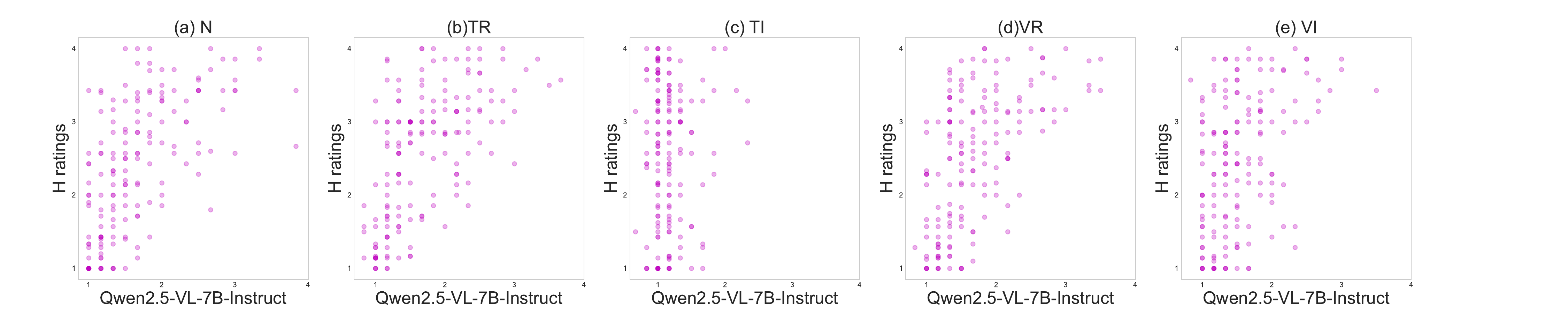}
    \includegraphics[width=\linewidth]{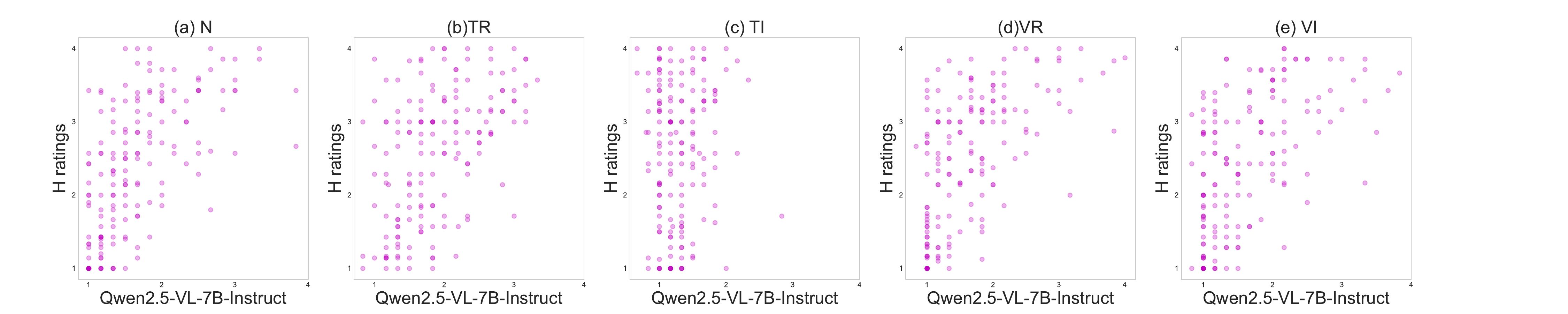}
    
    \includegraphics[width=\linewidth]{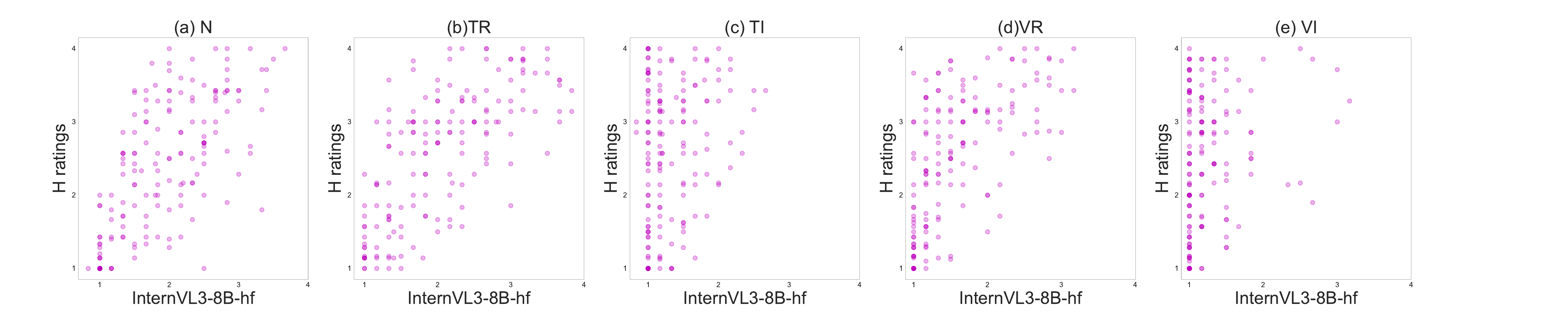}
    \includegraphics[width=\linewidth]{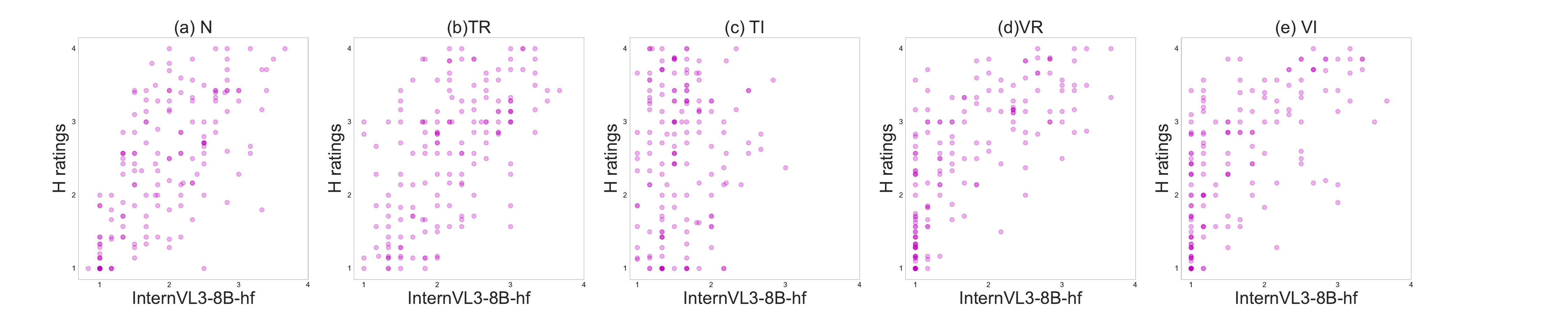}
    \includegraphics[width=\linewidth]{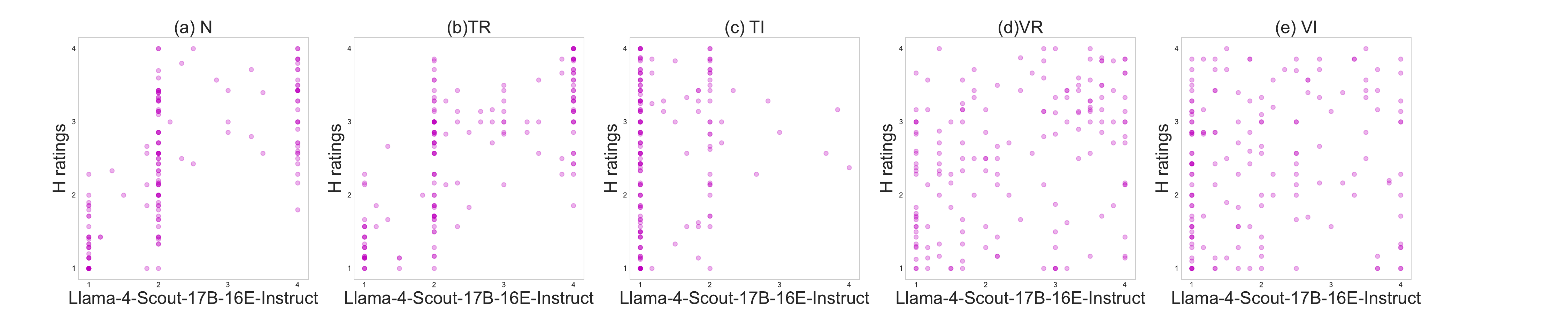}
    \includegraphics[width=\linewidth]{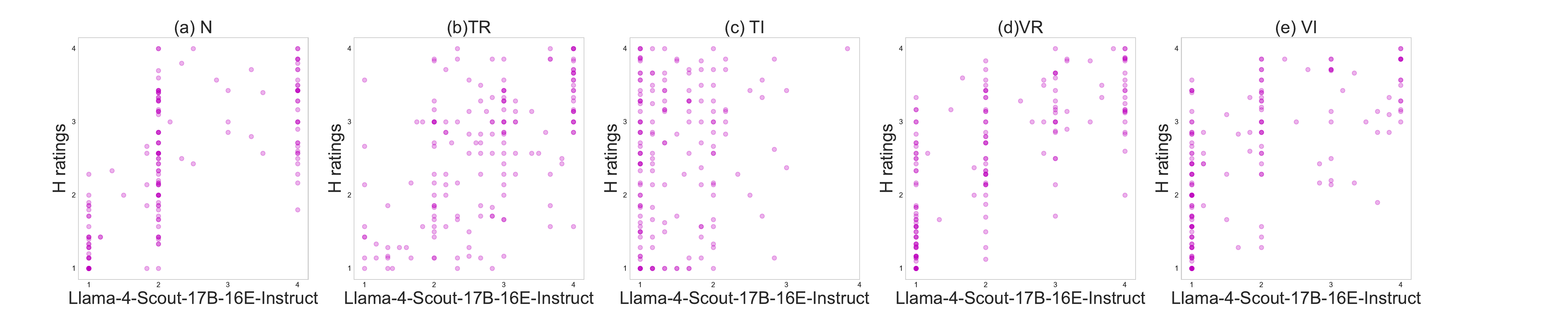}
    \caption{Ratings by humans (Y) and \textbf{open-source} models (X). Single-turn prompting followed by two-turn prompting for each model.}
    \label{fig:human-model-opensource}
\end{figure*}



\noindent

\end{document}